# On-premises machine translation of Japanese medical lecture slides into English: a blinded comparison with cloud-based services and human translation

Feng Han[1*], Atsushi Yoshida[1,2*], Natsuki Sato[2], Emir Turkes[2], Hiroki Endo[2], Kohsuke Kudo[2]

[1] Division of AI Support for Medical Research, Research Center for Cooperative Projects, Faculty of Medicine, Hokkaido University, Sapporo, Japan

[2] Department of Diagnostic Imaging, Faculty of Medicine, Hokkaido University, Sapporo, Japan

[*] Correspondence to:
Feng Han (hanfenghokudai@gmail.com)
Atsushi Yoshida (atsushi_yoshida@med.hokudai.ac.jp)

## Abstract

**Background:** Translating medical lecture slides requires preserving meaning and layout. Cloud services raise concerns about external data transfer. We evaluated whether an on-premises pipeline could produce editable English drafts.

**Methods:** We translated six publicly available Japanese lecture decks on radiology and medical artificial intelligence (298 slides) using DeepL and a local pipeline combining a large language model, a course-specific glossary and rule-based layout repair. Human translations were available for five decks. We evaluated cloud-based slide rewriting with Gemini and GPT on 60 slides from three decks. Blinded raters assessed layout on 120 slides across two sessions. For the local pipeline, DeepL and human translations, two bilingual raters assessed adequacy and a native English speaker assessed fluency on 60 segments. The same speaker post-edited 40 other segments. We compared logged processing times with estimated manual effort.

**Results:** Mean adequacy scores for the local pipeline, DeepL and human translations were 4.89, 4.70 and 4.74 out of 5, respectively, with low inter-rater agreement (weighted $\kappa = 0.14$). Mean fluency scores were 4.72, 4.63 and 4.73, respectively. The paired local–human difference was −0.02 (95% confidence interval [CI] −0.27 to 0.25). The editor revised 1/40, 7/40 and 10/40 segments, respectively. Glossary-term F1 scores were 0.81, 0.70 and 0.72, respectively. Only the local pipeline received the glossary, derived from human translations of four evaluated decks. In paired within-session comparisons, the layout error rate for the updated pipeline (v0.2.1) was 14.6 percentage points lower than DeepL’s (95% CI 7.4 to 21.9, 28 slides) but 13.9 points higher than for human translations (95% CI 9.0 to 19.3, 19 slides) and 9.3 points higher than GPT’s (95% CI 2.9 to 15.8, 60 slides). A rater noted small text on 18/120 slides from the updated pipeline. Gemini and GPT each left 6/60 slides entirely untranslated, compared with 0/120 for the local pipeline. Local processing averaged 27 minutes per deck, versus an estimated 5.5 hours for manual translation and revision.

**Conclusions:** The pipeline produced highly rated drafts without external data transfer. Layout and readability still warrant human review. Workload savings remain uncertain because full-deck review time was not measured.

## Background

Japanese universities have introduced English-medium instruction as part of efforts to internationalise higher education [1]. At Hokkaido University, the Graduate School of Medicine has offered courses in English and prepared English versions of lecture materials to support international students [2]. When lecturers adapt an existing course for English-medium instruction, they may need to translate slides originally prepared in Japanese and update both versions as the course evolves.

Lecturers at one Japanese university reported that preparing classes in English took longer than preparing them in Japanese [1]. In a separate interview study, one instructor expressed concern about translating Japanese materials accurately, while others wanted help proofreading the English on their lecture slides [3].

At our institution, administrative staff translate the slides into English and the lecturer reviews the translation. The staff member responsible for this work estimated that translation and revision took several hours per deck. Machine translation could assist with the first draft if it preserves medical meaning and produces an editable file that lecturers can readily review and revise.

Recent evaluations have shown that large language models (LLMs) can achieve competitive machine translation performance across multiple language pairs, although performance varies across domains [4]. In health care, studies of machine translation for discharge instructions [5, 6] and patient education materials [7] have reported differences in translation accuracy across languages. In medical education, Chen et al. [8] compared four machine translation tools with professional human translation of critical care teaching texts using blinded bilingual clinician ratings, automated translation metrics and usability assessments. Performance varied across languages and tools. Recent work on the translation of lecture materials has also explored speech translation of oncology training videos [9], the combined translation of lecture audio and slides [10], and the dubbing of lecture videos [11].

For medical schools, two further considerations are how well the translation preserves the slide layout and where the teaching materials are processed.

*Layout preservation.* Slide translation must preserve the spatial relationships between text and other visual elements. English translations may require substantially more space than the corresponding Japanese text, causing translated labels to overflow their text boxes, obscure figures or extend beyond slide boundaries. Layout-preserving translation methods have been developed for PDF documents [12, 13]. For lecture slides, an additional requirement is to retain the editability of the presentation file so that lecturers can revise the translated material. Kajita et al. [14] addressed layout preservation in Japanese-to-English slide translation using a cloud-based LLM to rewrite the internal markup of each slide and select among multiple candidates. They evaluated the resulting layouts by calculating the proportion of elements with layout errors on each slide.

*Data governance and external data transfer.* Medical lecture slides may contain unpublished figures, third-party copyrighted material and, in clinical subjects, patient-derived images. Cloud-based document translation and slide rewriting require teaching materials to be transferred to an external provider. Whether such transfers are permissible depends on institutional policies, usage rights and service agreements. Some content in the original slides at our institution cannot be made public. We used publicly available versions for all comparisons. For slides subject to restrictions on external processing, an on-premises workflow would allow translation within the institution.

A scoping review of artificial intelligence (AI) in medical education called for closer examination of its potential risks [15]. Guidance for educators identifies privacy, data ownership and security as specific concerns [16]. In clinical informatics, one approach to addressing these concerns has been to deploy open-weight language models locally. Several studies have demonstrated that locally deployed models can perform text-processing tasks on clinical documents without transferring data outside the hospital [17, 18].

Despite these developments, evidence on the use of locally deployed LLMs to translate editable medical lecture slides while preserving their layout remains limited. BOOM supports the translation of editable slide text and text embedded in images, but its image benchmark did not assess the layout of rendered lecture slides [10]. GlobalizeEd evaluated lecture dubbing, leaving the quality of editable presentation files unexamined [11]. On a medical slide, even an accurately translated label can obscure the anatomical structure it identifies.

Kajita et al. [14] evaluated slides from programming and machine learning courses. They used Gemini for their main layout comparison and reported failures with other models during preliminary testing. For medical lectures, it remains unclear how well this procedure preserves layout across models and how often it leaves entire slides untranslated.

Chen et al. [8] measured the time needed to generate and edit machine translations of medical teaching texts. Reviewing a translated slide deck also involves checking for missing content, obscured figures and text that is too small to read. To judge whether an automated draft is useful, medical schools need to know how its text and layout compare with those of the slides their staff currently prepare. Processing time alone cannot establish the effect on staff workload.

We therefore developed a translation pipeline that runs entirely on a single institutional workstation and compared it with a commercial cloud-based translation service (DeepL) and the institution’s existing human translations. On a subset of the slides, we also evaluated two implementations of the cloud-based LLM slide-rewriting method described by Kajita et al. [14], using Gemini and GPT. We addressed the following research questions.

1. How does on-premises translation compare with DeepL and human translation in terms of adequacy and fluency? How closely does each method adhere to the study glossary, and how much post-editing does its output require?

2. For each translation method, what proportion of slide elements have layout errors, and how often are entire slides left untranslated?

3. Where does the on-premises pipeline tend to fail, and what are the implications of these failures for its use in medical schools?

4. How does the automated processing time of the on-premises pipeline compare with the estimated working time required for conventional manual translation and revision?

# Methods

## Study design

This was a comparative evaluation of translation methods applied to the same lecture material, with blinded human assessment (Fig. 1). No students or patients took part.

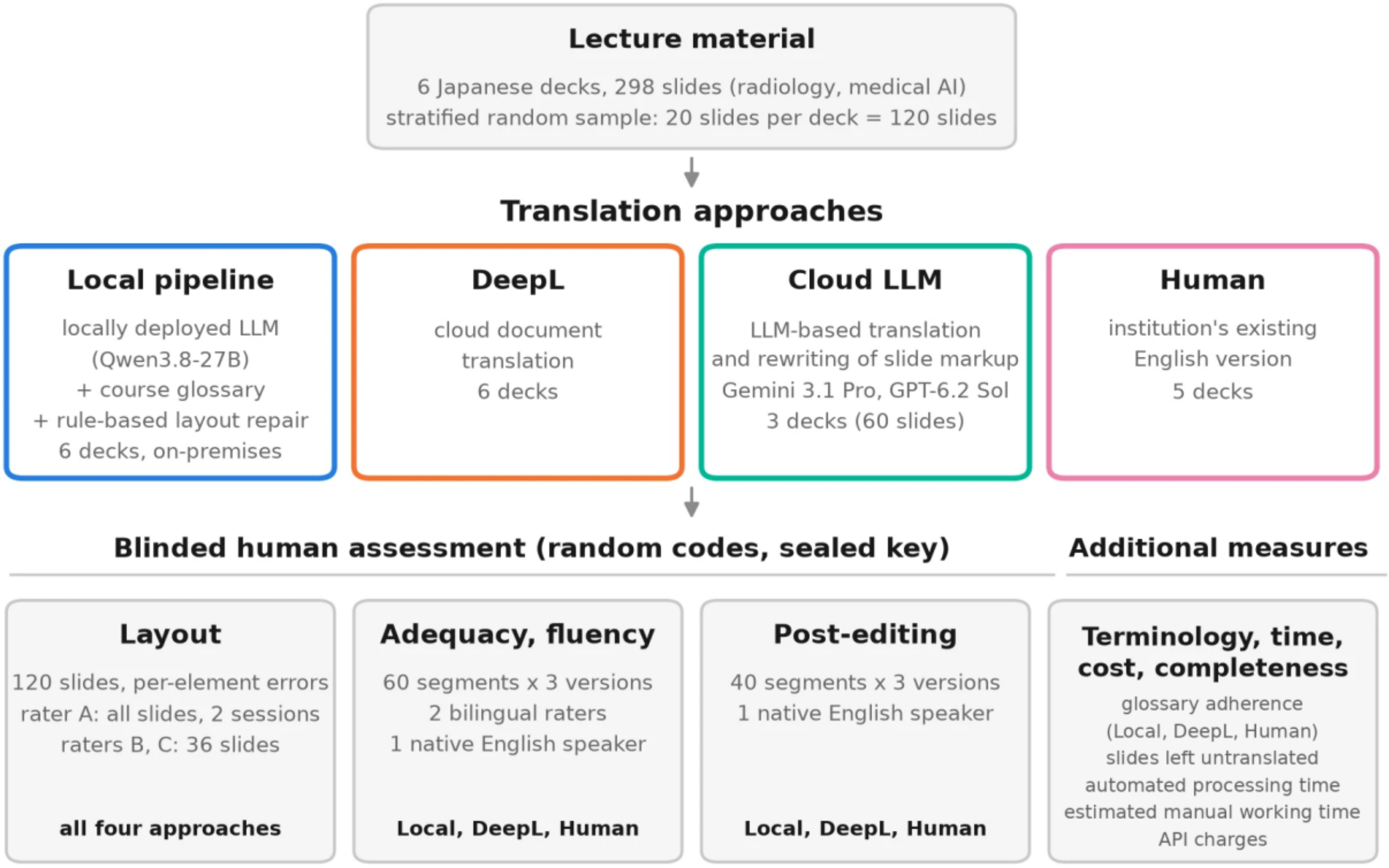

**Fig. 1.** Study design. Four translation approaches were evaluated on six Japanese lecture decks (298 slides). Blinded layout assessment used 120 sampled slides. Text-quality assessments and glossary adherence covered Local, DeepL and Human only. Additional measures included logged automated processing time and estimated manual working time.

## Lecture material

We used six Japanese lecture decks from the Clinical AI Human Resources Development Program (CLAP) at Hokkaido University (Table 1). CLAP trains individuals to develop AI-based solutions to healthcare challenges [19]. The selected lectures covered radiology, medical imaging and medical AI research, topics included in the programme’s published lecture schedule [20]. For all six decks, we used the versions publicly available online, from which non-public content in the original teaching materials had been removed before publication. Embedded audio narration was removed before processing. Five decks had an existing English version produced by the institution's usual process (translation by administrative staff, checked by the lecturer). The English version of the remaining deck (P5) had been restructured, so no slide-by-slide comparison with the human translation was possible.

From the 298 slides we drew a stratified random sample of 20 slides per deck (120 slides). The sample was fixed before any system output was inspected and was used for all human evaluation of layout.

**Table 1.** Lecture decks and available versions.

| Deck | Topic | Slides | Versions |
| --- | --- | --- | --- |
| P1 | AI research with large language models | 30 | Local, DeepL, Cloud LLM, Human |
| P2 | Principles of MRI | 72 | Local, DeepL, Cloud LLM, Human |
| P3 | X-ray, CT and radiation exposure | 76 | Local, DeepL, Cloud LLM, Human |
| P4 | Medical imaging techniques | 44 | Local, DeepL, Human |
| P5 | Practical aspects of diagnostic-imaging AI research | 29 | Local, DeepL |
| P6 | Nuclear medicine (PET) | 47 | Local, DeepL, Human |

## Translation methods

**Local pipeline (Local).** The pipeline extracts editable text from slide elements, translates it using an open-weight language model (Qwen3.8-27B, 27.3 billion parameters, Ollama model tag qwen3.8:27b-mtp-bf16 [21]) running on a local workstation, writes the English text back into the original presentation file and then repairs the layout (Fig. 2). The pipeline incorporates three key components.

- *Course glossary.* The glossary was constructed from 797 aligned Japanese–English segments from decks P1–P4. A local language model extracted 916 candidate term pairs using the existing human translations as the source of English equivalents. A study author manually screened and adjudicated the candidates, retaining 220 Japanese–English term pairs. The project glossary designated 46 of these terms as clinically or technically critical. Recall was reported separately for this subset. P6 was not used to construct the glossary, and P5 had no alignable human translation. Only glossary terms occurring in the deck being translated were supplied to the local model.

- *Formatting preservation.* The updated pipeline (v0.2.1) preserves inline formatting, including text colour, boldface, underlining, superscripts, subscripts and hyperlinks, by transferring it to the corresponding English text. Platform-specific fonts are replaced with more widely available alternatives to improve cross-platform compatibility.

- *Rule-based layout repair.* A fixed set of rules resizes text boxes to fit their content, repositions elements extending beyond slide boundaries, reduces font sizes proportionally to a minimum of 60% of their original size, and separates overlapping text boxes. When text overlaps an image, the pipeline examines the underlying image region and retains the text in its original position if the region is empty. During slide translation, the language model generates the English text, while subsequent layout adjustments are governed by fixed rules.

The local pipeline ran on an NVIDIA DGX Spark workstation (GB10, 128 GB unified memory, 121 GiB reported by the operating system). Inference used BF16 weights without low-bit quantisation. We set the temperature to 0 to limit sampling variability and disabled thinking mode so that the model generated translations directly. The pipeline was implemented in Python using python-pptx for presentation file manipulation and Ollama for local LLM inference. All processing was performed on-premises without transferring slide content to external services. The implementation is available at https://github.com/tukikouyou/translate_prism.

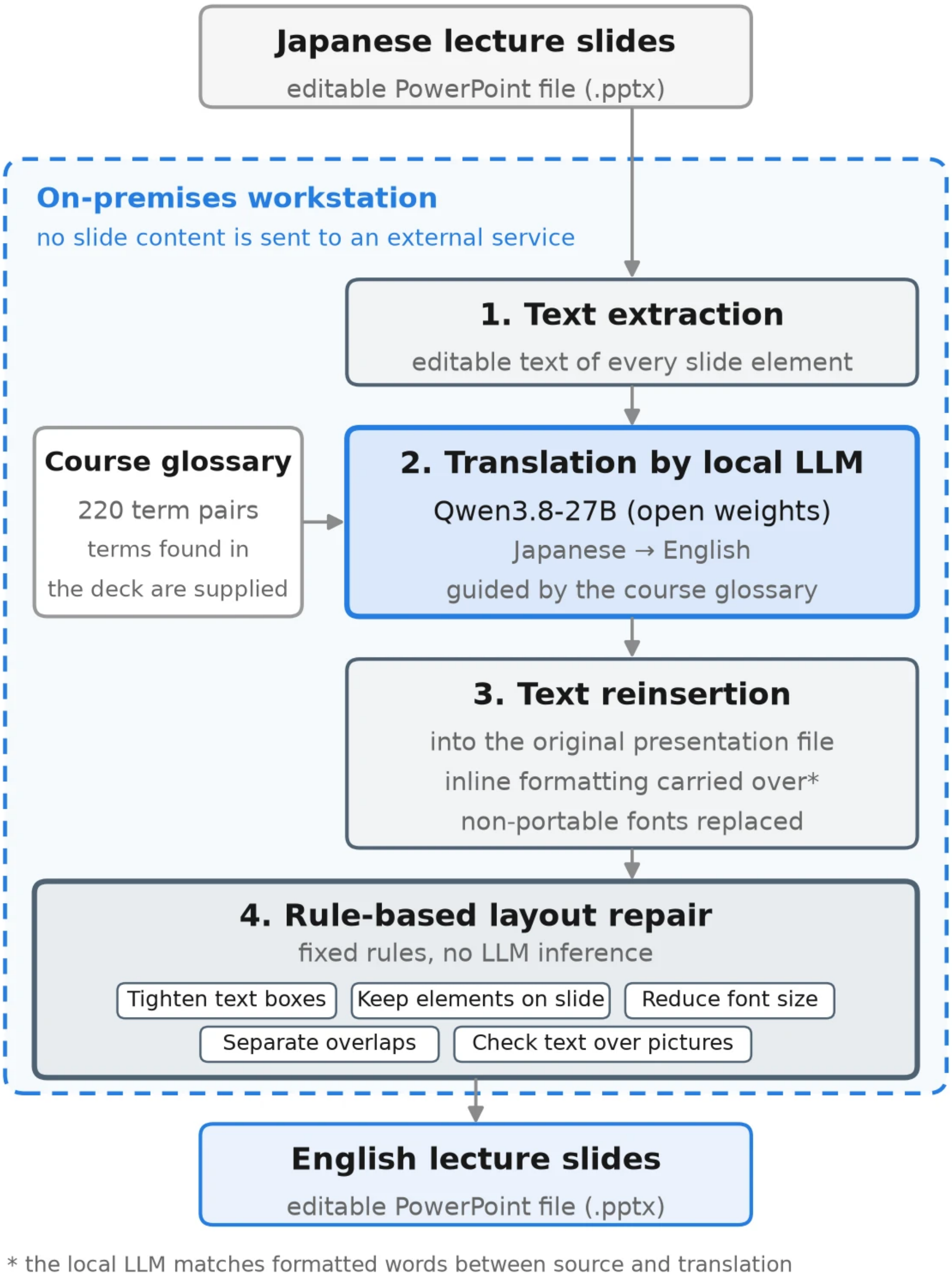

**Fig. 2.** On-premises translation pipeline. Editable text is extracted from the original Japanese presentation and translated using a locally deployed LLM with relevant terms from a course-specific glossary. The translated text is reinserted with inline formatting preservation and font substitution, followed by rule-based layout repair without LLM inference. All processing takes place on the local workstation, and the output remains an editable PowerPoint file.

**Cloud document translation (DeepL).** The publicly available versions of all six lecture decks were translated using the DeepL document translation API (Free plan), without the course-specific glossary. The translated files were used without further modification.

**Cloud language-model slide rewriting (Cloud LLM).** We re-implemented the method of Kajita et al. [14]. For each slide, a cloud large language model translates the slide's internal markup (two variants), edits the markup to correct the layout (three variants of each), and finally selects the best of the eight candidates from rendered images; this is nine model requests per slide. A response that could not be used as a slide was requested once more, and if it failed again the slide was left as in the previous step. We reproduced the original method using an updated Gemini model, Gemini 3.1 Pro (Google), because the model used in the original study was no longer available. We further extended the evaluation by applying the same method to GPT-6.2 Sol (OpenAI) to examine its applicability across different LLMs.

To limit processing costs, the cloud LLM evaluation was restricted to the 60 sampled slides from decks P1–P3. These three decks were selected to cover different challenges in slide translation.

**Human translation (Human).** We used the institution’s existing English versions of decks P1–P4 and P6, which could be matched slide by slide to the Japanese originals.

## Outcomes and assessment

All raters were blinded to the translation methods. Slide versions and text segments were presented in random order under randomly assigned codes. The key linking the codes to the translation methods remained sealed until all ratings had been returned.

Layout. Each slide version was rendered using Microsoft PowerPoint 2019 for Windows and presented alongside the original Japanese slide. Raters assessed four types of layout errors: overlapping elements that obscured content, text overflow, elements extending beyond slide boundaries, and missing elements. Contact between elements without obscuring content and untranslated Japanese text embedded in images were not considered layout errors. Following Kajita et al. [14], the layout error rate (LER) was calculated for each slide as the proportion of elements with at least one layout error. For each translation method, the mean LER was calculated by averaging the slide-level LERs. Raters could also provide free-text comments on additional visual issues.

Layout assessment was conducted in two sessions, as summarised in Table 2. In the first session, Rater A, a study author, evaluated all available versions of the 120 sampled slides, including Local (v0.2.0, n = 120), DeepL (n = 120), Human (n = 100) and Cloud LLM (Gemini, n = 60). In the second session, Rater A evaluated the updated local pipeline (v0.2.1, n = 120) and Cloud LLM (GPT, n = 60). The update introduced changes to inline formatting preservation and font compatibility and removed a source of randomness in layout repair. The English translations and the underlying layout repair strategy remained unchanged.

To assess consistency between raters, two additional raters (Raters B and C) independently evaluated all available versions of a subset of 36 slides during the first session.

To assess intra-rater agreement across sessions, Rater A reassessed 78 slide versions from the first session under newly assigned random codes in the second session. These comprised 27 Local (v0.2.0), 28 DeepL, 19 Human and four Cloud LLM (Gemini) versions. Their inclusion ensured that at least two versions of each sampled slide were presented in the second session. The reassessed DeepL and Human versions provided 28 and 19 matched slides, respectively, for the primary within-session comparisons with Local (v0.2.1). The comparison with Cloud LLM (GPT) included all 60 matched slides evaluated in the second session.

In the first session, Rater A also performed a blinded pairwise preference assessment of 30 pairs of slide versions to examine the relationship between LER and overall visual preference.

**Table 2. Design of the two layout assessment sessions.**

| Translation method | Session 1: Rater A | Session 1: Raters B and C[a] | Session 2: Rater A |
| --- | --- | --- | --- |
| Local (v0.2.0) | 120 | 36 | 27[b] |
| Local (v0.2.1) | — | — | 120 |
| DeepL | 120 | 36 | 28[b] |
| Cloud LLM (Gemini) | 60 | 18 | 4[b] |
| Cloud LLM (GPT) | — | — | 60 |
| Human | 100 | 30 | 19[b] |
| Total | 400 | 120 | 258 |

[a] Raters B and C independently assessed the same subset of 36 sampled slides.

[b] Previously assessed slide versions were reassessed under new random codes.

Values indicate the number of slide versions assessed per rater. A dash indicates that the corresponding version was not assessed.

As a supplementary analysis, we compared element-level error flags from the automatic layout checker used during development with human assessments of Local (v0.2.0), calculating precision and recall.

**Objective formatting checks.** As a supplementary file-level analysis of the two versions of the local pipeline, we examined 124 translated segments in the fixed slide sample whose source text contained multiple inline formatting styles. We counted segments retaining all source inline formatting and counted references to macOS-specific fonts in the output files before and after the update. These checks assessed formatting preservation and font portability separately from the visual layout ratings.

**Adequacy and fluency.** Sixty text segments (12 from each of the five decks with a human translation) were sampled, each in three versions (Local, DeepL, Human), giving 180 items in random order. Two bilingual raters (Raters D and E) scored adequacy against the Japanese source on a five-point scale. A native speaker of American English who did not see the source scored fluency on a five-point scale. The output of the cloud language-model method, which existed only for the sampled slides of three decks, was not included in this or the following text assessments; the text quality of that method was not evaluated in this study.

**Post-editing.** A separate sample of 40 segments in the same three versions (120 items) was given to the same rater, who edited each until it was acceptable for teaching. We recorded whether the editor changed the segment, the proportion of words changed between the original and post-edited English versions, and the time spent reviewing each item. Word-level edits provide a measure of post-editing effort [22].

**Terminology.** For the 985 aligned segments of the five decks with a human translation, we computed how often glossary terms present in the source were rendered with the glossary's English term (F1 over occurrences, and recall for critical terms). Only the local pipeline was given the study glossary. Because P1–P4 contributed to glossary construction and also to the evaluation, this measure assesses adherence to a glossary derived from prior human translations within the observed workflow, rather than performance on an independent terminology benchmark. It does not isolate the translation ability of the underlying engines.

**Completeness, time and cost.** We counted slides returned without translation and recorded the charges for the cloud language-model method. Local automated processing times for all six lecture decks were obtained from system logs. The administrative staff member responsible for preparing the English lecture materials provided approximate working times for conventional manual slide translation and revision of the same six decks, including the deck without a slide-aligned human translation. Local processing time included automated translation and layout repair but excluded subsequent human review.

## Statistical analysis

Translation methods were compared using matched slides or text segments. Mean paired differences were estimated with 95% confidence intervals (CIs) obtained by bootstrap resampling stratified by lecture deck (10,000 resamples). Pairwise comparisons were performed using the Wilcoxon signed-rank test, and comparisons involving three matched versions were performed using the Friedman test. For layout outcomes, within-session paired comparisons were prioritised to minimise the potential influence of between-session differences in assessment. Cross-session comparisons were reported as supplementary analyses. As no equivalence or non-inferiority margin was prespecified, differences in text quality were reported with confidence intervals without making formal claims of equivalence or non-inferiority.

Because slides within the same lecture deck may share content and layout characteristics, we conducted a sensitivity analysis of paired LER differences using cluster bootstrap resampling at the deck level. This analysis was restricted to session 1, which included the full available samples for comparisons of Local (v0.2.0) with DeepL, Human and Cloud LLM (Gemini). Each comparison involved only three to six decks, limiting the precision of the resulting confidence intervals.

For element-level layout judgements, pairwise agreement was assessed using Cohen’s kappa ($\kappa$) [23], and agreement among the three raters was assessed using Fleiss’ $\kappa$ [24]. Agreement between the two adequacy raters was assessed using quadratically weighted Cohen’s $\kappa$ [25].

Estimated manual working times and recorded automated processing times were summarised descriptively because the latter excluded subsequent human review and correction. P values were not adjusted for multiple comparisons. All statistical analyses were conducted using Python 3.12, NumPy 1.26.4 and SciPy 1.17.1.

## Use of generative AI

During manuscript preparation, the authors used ChatGPT (OpenAI) to assist with literature searches, drafting and English-language editing. The authors reviewed and revised the content as necessary and take full responsibility for the final manuscript.

# Results

## Layout

An example slide is shown in Fig. 3. Mean slide-level LERs were 2.4% for Human, 2.7% for Cloud LLM (GPT), 4.2% for Cloud LLM (Gemini), 13.6% for Local (v0.2.1), 15.6% for Local (v0.2.0), and 29.2% for DeepL (Table 3, Fig. 4). In the within-session paired comparisons in session 2, Local (v0.2.1) had a lower LER than DeepL but higher LERs than Human and Cloud LLM (GPT). Full-sample comparisons in session 1 using Local (v0.2.0) and supplementary cross-session comparisons showed the same directions of difference (Table 4).

**Table 3.** Layout error rate on the sampled slides (Rater A). Lower is better.

| Version | Session | Slides | Layout error rate (%) | 95% CI | Slides with no error (%) |
| --- | --- | --- | --- | --- | --- |
| Human | 1 | 100 | 2.4 | 1.2 to 3.8 | 86.0 |
| Cloud LLM (GPT) | 2 | 60 | 2.7 | 0.2 to 6.1 | 93.3 |
| Cloud LLM (Gemini) | 1 | 60 | 4.2 | 1.6 to 7.3 | 85.0 |
| Local (v0.2.1) | 2 | 120 | 13.6 | 10.1 to 17.2 | 60.0 |
| Local (v0.2.0) | 1 | 120 | 15.6 | 12.2 to 19.0 | 55.0 |
| DeepL | 1 | 120 | 29.2 | 24.9 to 33.4 | 30.0 |

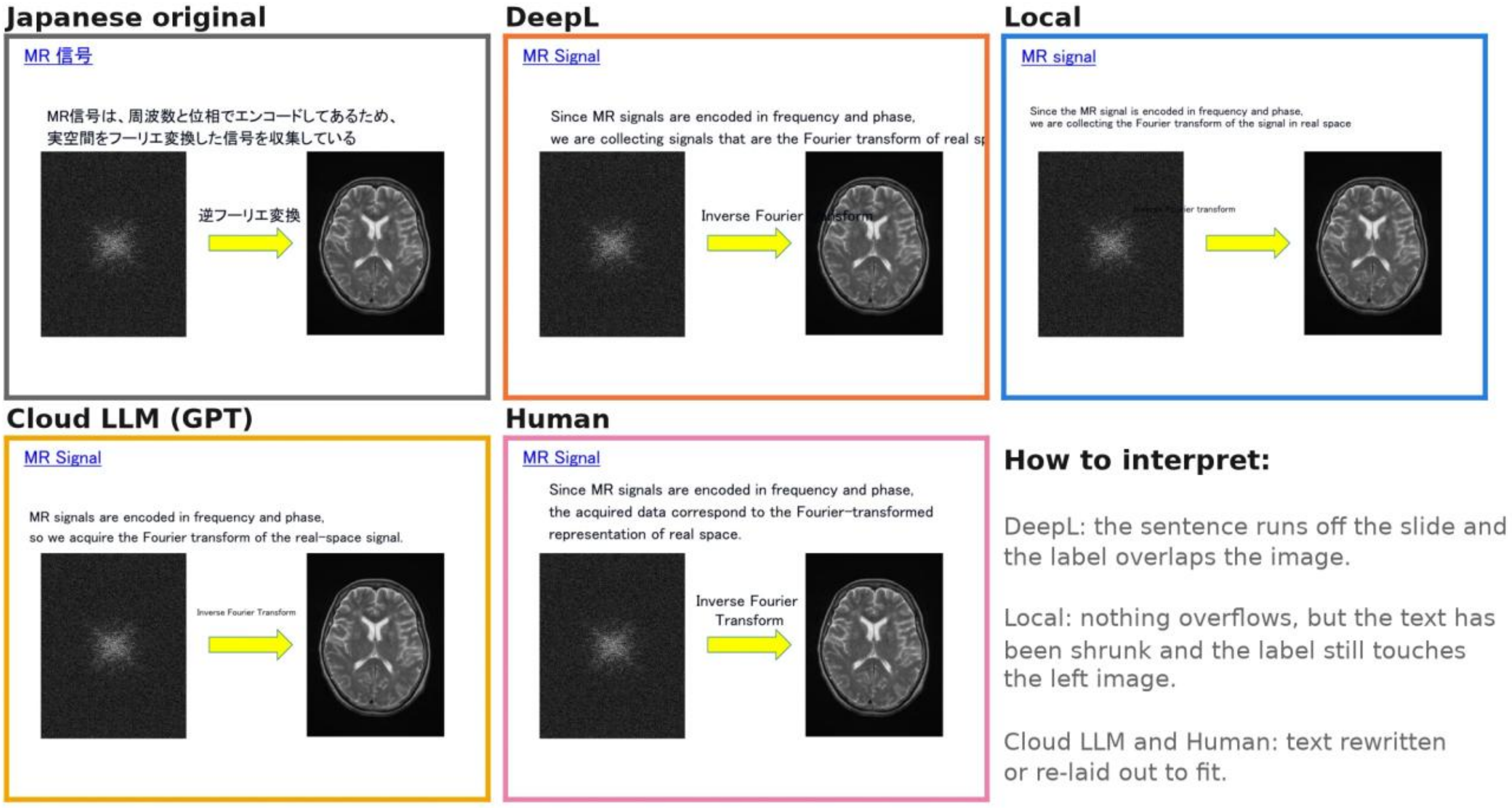

**Fig. 3.** One sampled slide (deck P2) in the Japanese original and four English versions: DeepL, Local, Cloud LLM (GPT) and Human.

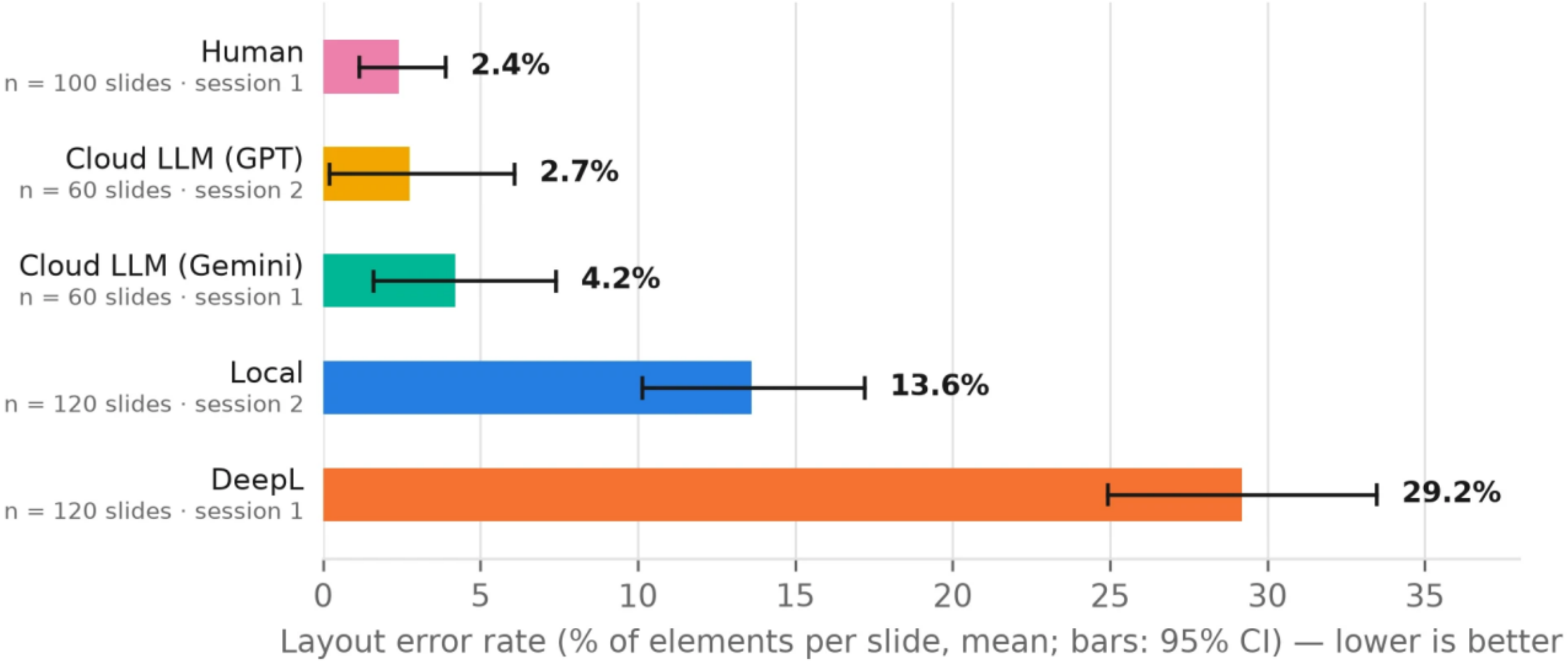

**Fig. 4.** Layout error rate by method (Rater A). Bars show the mean over slides; lines show 95% bootstrap confidence intervals. Methods differ in sample coverage and assessment session; paired comparisons are reported in Table 4.

**Table 4.** Paired comparisons of layout error rate on the same slides (percentage points).

| Comparison | Slides | Local | Comparator | Difference (95% CI) | P |
| --- | --- | --- | --- | --- | --- |
| Within one session | | | | | |
| Local (v0.2.1) vs. Cloud LLM (GPT), session 2 | 60 | 12.1 | 2.7 | 9.3 higher (2.9 to 15.8) | 0.008 |
| Local (v0.2.1) vs. DeepL re-assessed in session 2 | 28 | 16.7 | 31.3 | 14.6 lower (7.4 to 21.9) | 0.002 |
| Local (v0.2.1) vs. Human re-assessed in session 2 | 19 | 15.7 | 1.8 | 13.9 higher (9.0 to 19.3) | <0.001 |
| Local (v0.2.0) vs. DeepL, session 1 | 120 | 15.6 | 29.2 | 13.6 lower (9.9 to 17.6) | <0.001 |
| Local (v0.2.0) vs. Human, session 1 | 100 | 14.8 | 2.4 | 12.4 higher (8.5 to 16.5) | <0.001 |
| Local (v0.2.0) vs. Cloud LLM (Gemini), session 1 | 60 | 13.2 | 4.2 | 9.0 higher (3.1 to 15.2) | 0.014 |
| Across sessions | | | | | |
| Local (v0.2.1, session 2) vs. DeepL (session 1) | 120 | 13.6 | 29.2 | 15.6 lower (11.5 to 19.8) | <0.001 |
| Local (v0.2.1, session 2) vs. Human (session 1) | 100 | 13.8 | 2.4 | 11.4 higher (7.3 to 15.7) | <0.001 |
| Local (v0.2.1, session 2) vs. Cloud LLM (Gemini, session 1) | 60 | 12.1 | 4.2 | 7.9 higher (2.0 to 14.1) | 0.037 |

On the 27 slides for which both local versions were assessed in session 2, LERs were 12.4% for Local (v0.2.0) and 11.5% for Local (v0.2.1); the two versions differed on one slide. In a cross-session comparison of the two cloud implementations on the same 60 slides, the LER was 2.7% for GPT and 4.2% for Gemini (Gemini minus GPT: 1.5 percentage points, 95% CI −2.9 to 5.8; $P = 0.42$).

LERs varied across lecture decks (Fig. 5). For Local (v0.2.1), the LER was 4.6% on P1, 6.4% on P2, 25.2% on P3, 23.1% on P4, 12.9% on P5 and 9.5% on P6. On P3, LERs for Cloud LLM (Gemini) and Cloud LLM (GPT) were 5.6% and 8.2%, respectively. In the deck-level bootstrap analysis of session 1, the 95% CIs for the paired LER differences were 8.2 to 18.3 percentage points (DeepL minus Local), 3.6 to 22.3 (Local minus Human), and −1.8 to 24.9 (Local minus Cloud LLM [Gemini]).

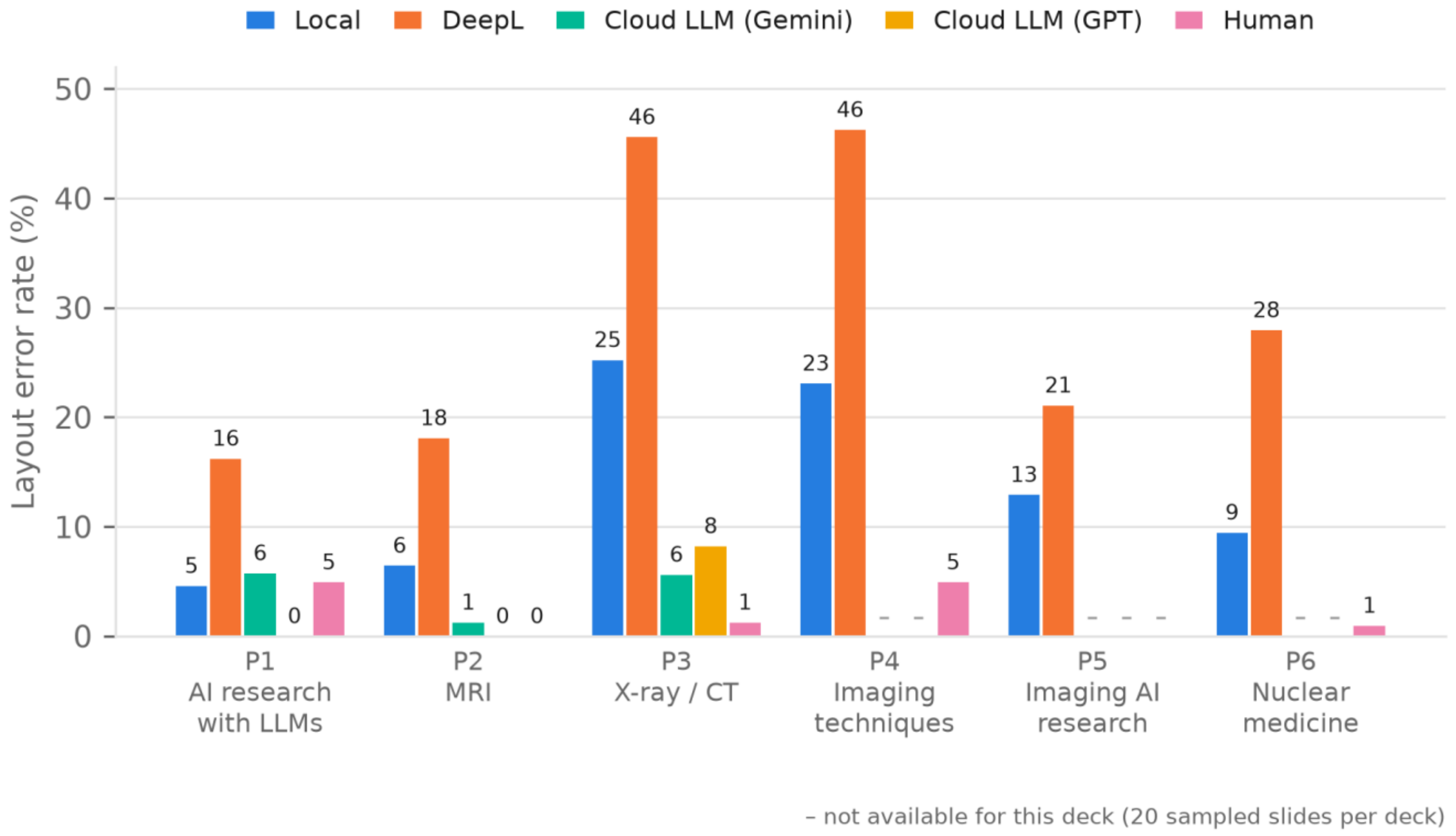

**Fig. 5.** Layout error rate by lecture deck. Local (v0.2.1) and GPT were assessed in session 2; DeepL, Gemini and Human were assessed in session 1. Dashes indicate unavailable versions.

*Reliability of the layout assessment.* On the 36-slide subset (885 elements), Fleiss’ kappa was 0.61 and pairwise Cohen’s kappa ranged from 0.53 to 0.65. All three raters recorded higher LERs for DeepL than for Local (v0.2.0), and lower LERs for Human and Cloud LLM (Gemini) than for Local (v0.2.0) (Table 5). For the 78 slide versions reassessed by Rater A (725 elements), agreement was 94.9% (Cohen’s kappa = 0.83); mean LERs were 16.9% in session 1 and 16.0% in session 2. The Spearman correlation between LER differences and blinded pairwise preference was 0.73 (30 pairs).

**Table 5.** Layout error rate (%) on the 36-slide subset in session 1, by rater.

| Version | Slides | Rater A | Rater B | Rater C |
|---|---|---|---|---|
| Human | 30 | 3.3 | 0.8 | 2.2 |
| Cloud LLM (Gemini) | 18 | 4.7 | 4.4 | 5.7 |
| Local (v0.2.0) | 36 | 18.4 | 13.1 | 9.6 |
| DeepL | 36 | 35.5 | 29.3 | 26.5 |

## Quality of the English text

These assessments cover the local pipeline, DeepL and human translation; the cloud language-model method was not assessed for text quality.

Mean adequacy scores for Local, DeepL and Human were 4.89, 4.70 and 4.74 out of 5, respectively (Table 6, Fig. 6). The two adequacy raters gave identical scores to 132 of 180 items (quadratic-weighted kappa = 0.14). Rater D assigned mean scores of 4.93, 4.53 and 4.68 to Local, DeepL and Human, respectively (Friedman $P = 0.0018$). The corresponding scores for Rater E were 4.85, 4.87 and 4.80 (Friedman $P = 0.41$). The paired adequacy differences between Local and Human were 0.25 (95% CI 0.10 to 0.42) for Rater D and 0.05 (95% CI −0.08 to 0.18) for Rater E.

Mean fluency scores for Local, DeepL and Human were 4.72, 4.63 and 4.73 out of 5, respectively (Friedman $P = 0.94$). The paired mean differences for Local relative to DeepL and Human were 0.08 (95% CI −0.15 to 0.33) and −0.02 (95% CI −0.27 to 0.25), respectively.

Glossary-term F1 scores for Local, DeepL and Human were 0.81, 0.70 and 0.72, respectively. Recall for the 46 critical terms was 0.96, 0.82 and 0.83, respectively. Local matched the glossary wording for 218 of the 228 occurrences of these terms. Only Local received the study glossary.

The native English speaker edited 1 of 40 segments from Local, 7 of 40 from DeepL and 10 of 40 from Human (Friedman $P = 0.019$). The edit to the single Local segment involved only whitespace and line breaks. The proportions of words changed were 0.0%, 2.4% and 5.0%, respectively. No statistically significant difference in editing time was detected (Friedman $P = 0.22$).

**Table 6.** Text quality of three versions.

| Measure | Local | DeepL | Human | Comparison |
|---|---|---|---|---|
| Adequacy, Rater D (1–5; 60 segments) | 4.93 | 4.53 | 4.68 | Local − DeepL 0.40 (0.20 to 0.62); Local − Human 0.25 (0.10 to 0.42) |
| Adequacy, Rater E (1–5; 60 segments) | 4.85 | 4.87 | 4.80 | Local − DeepL −0.02 (−0.13 to 0.10); Local − Human 0.05 (−0.08 to 0.18) |
| Adequacy, mean of two raters | 4.89 | 4.70 | 4.74 | Local − DeepL 0.19 (0.07 to 0.33); Local − Human 0.15 (0.03 to 0.28) |
| Fluency, one rater (1–5; 60 segments) | 4.72 | 4.63 | 4.73 | Local − DeepL 0.08 (−0.15 to 0.33); Local − Human −0.02 (−0.27 to 0.25); Friedman $P = 0.94$ |
| Glossary terms, F1 (985 segments)[a] | 0.81 | 0.70 | 0.72 | |
| Critical glossary terms, recall | 0.96 | 0.82 | 0.83 | |
| Segments edited by native speaker (of 40) | 1 | 7 | 10 | |
| Words changed (%) | 0.0 | 2.4 | 5.0 | Local vs. DeepL $P = 0.031$; vs. Human $P = 0.004$ |

Differences are means with 95% bootstrap confidence intervals. [a] Only the local pipeline was given the glossary, derived from existing human translations of P1–P4, which also contributed to the evaluation.

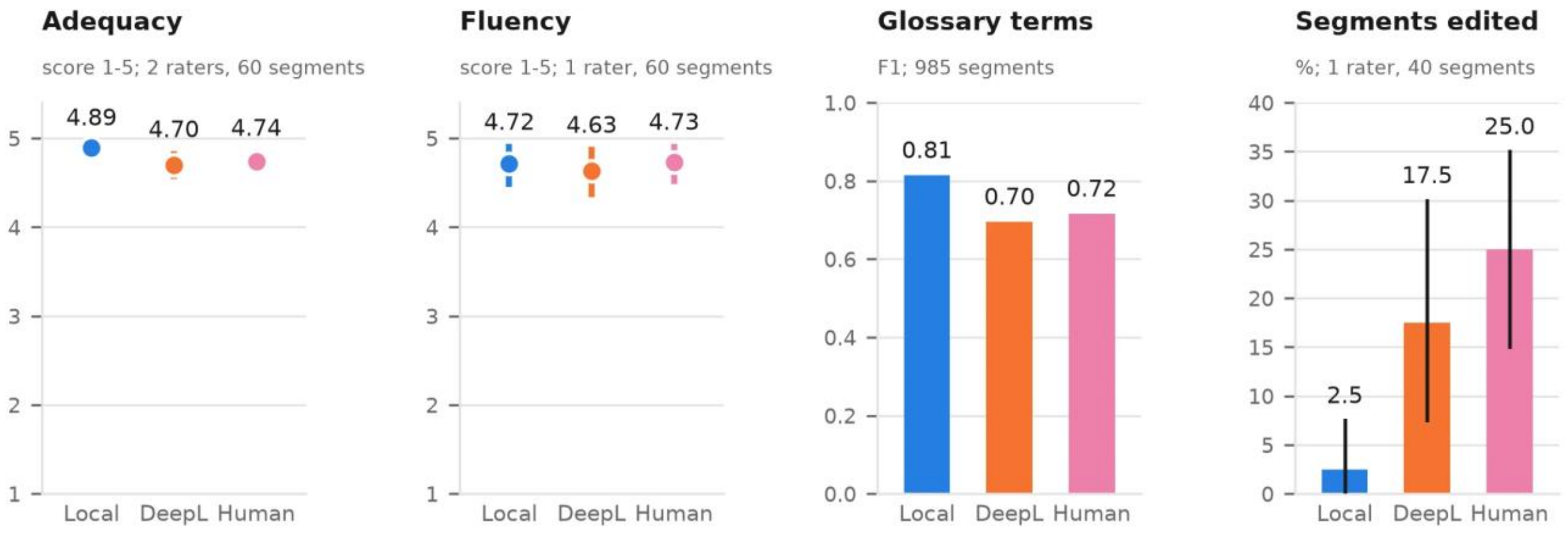

**Fig. 6.** Quality of the English text for Local, DeepL and Human. Adequacy scores are averaged over two raters; fluency and post-editing were assessed by one rater. Lines indicate 95% bootstrap confidence intervals where shown. Only the local pipeline received the glossary.

## Completeness, processing time and cost

Cloud LLM (Gemini) and Cloud LLM (GPT) each returned 6 of 60 sampled slides entirely untranslated (Table 7, Fig. 7). All six Gemini failures occurred in P2; five GPT failures occurred in P2 and one in P3. Four slides failed with both models. All failed slides had large internal markup. With Gemini, responses for these slides could not be parsed as slide markup. For GPT, 60 of the 160 first requests for P2 returned lists of text substitutions rather than rewritten slides. The untranslated slide outputs retained their original layout and had an LER of zero. After excluding each model’s six untranslated slides, we compared LER on the 54 matched slides remaining for that model. In session 1, mean LER was 13.4% for Local (v0.2.0) and 4.7% for Gemini (paired difference 8.7 percentage points, $P = 0.028$). In session 2, it was 12.9% for Local (v0.2.1) and 3.1% for GPT (paired difference 9.8 percentage points, $P = 0.011$).

No sampled slides were returned entirely untranslated by Local or DeepL (0/120 each); two Human slides were noted as untranslated (2/100). Estimated conventional manual working time averaged 5.5 hours per deck (range: 5.2–5.8 hours; six decks). Local automated processing took 19–39 minutes per deck (mean: 27 minutes; 162 minutes for 298 slides, approximately 33 seconds per slide), without per-request API charges. The mean automated processing time was 8.2% of the estimated mean conventional working time. The estimated cloud API charges were approximately 90 USD for 70 slides with Gemini and 59 USD for 62 slides with GPT, including pilot slides. DeepL incurred no API charges under the Free plan (Table 7).

**Table 7.** Practical characteristics of the methods.

| | Local | DeepL | Cloud LLM (Gemini) | Cloud LLM (GPT) | Human |
|---|---|---|---|---|---|
| Slides leave the institution | No | Yes | Yes | Yes | No |
| Slides returned untranslated | 0 of 120 | 0 of 120 | 6 of 60 | 6 of 60 | 2 of 100[a] |
| Model requests per slide | one translation pass; layout repair uses no model | — | 9 or more | 9 or more | — |
| Charge | no per-request API charges | 0 USD (API Free; cost records) | about 90 USD for 70 slides[b] | about 59 USD for 62 slides[b] | staff time |
| Automated processing time | 27 min per deck (19–39 min) | not recorded | not recorded | 0.5–1.5 h per 20 slides | — |
| Estimated manual working time | not measured | not recorded | not recorded | not recorded | 5.5 h per deck (5.2–5.8 h)[c] |

[a] Noted by the rater. [b] List prices at the time of the study, partly at batch-processing rates; includes pilot slides. [c] Staff estimates for the same six decks; subsequent human review time for Local was not measured.

## Error analysis of the local pipeline

In session 1, 165 of 963 elements in Local (v0.2.0) had layout errors, including 124 with overlaps. Of these 165 elements, 124 also had errors in DeepL, whereas 41 had errors only in Local. Among the 963 elements assessed in both outputs, 300 had errors in DeepL, of which 176 were not marked as erroneous in Local. Across all 989 elements assessed in DeepL, 306 had errors; the additional six errors occurred in elements without a corresponding entry in Local. The ten slides with the most errors accounted for 40% of the local errors. The median ratio of English to Japanese character counts was 3.3 for elements with errors and 2.4 for those without errors. Grouped shapes had the highest observed error proportion among element types (16/37).

In free-text comments, Rater A noted garbled characters, lost or incorrect inline formatting, and small text on 9, 14 and 28 of 120 slides, respectively, for Local (v0.2.0), and on 0, 2 and 18 of 120 slides for Local (v0.2.1) (Fig. 7). Garbled characters were also noted on seven DeepL slides and two Cloud LLM (GPT) slides. No small-text comments were recorded for DeepL or Cloud LLM (GPT).

In the file-level formatting analysis, 0 of 124 translated segments with multiple source formatting styles retained all inline formatting in Local (v0.2.0), compared with 122 of 124 (98.4%) in Local (v0.2.1). References to macOS-specific fonts decreased from 531 (31 in P3, 498 in P4 and 2 in P6) to zero. On the 27 slides for which both versions were assessed in session 2, Local (v0.2.0) received seven formatting or colour comments and two garbled-character comments, whereas Local (v0.2.1) received one colour comment.

For Local (v0.2.0), the automatic layout checker and human assessment shared 76 element-level error flags (precision 48%, recall 46%). The checker and human assessment also produced different rankings of the translation methods.

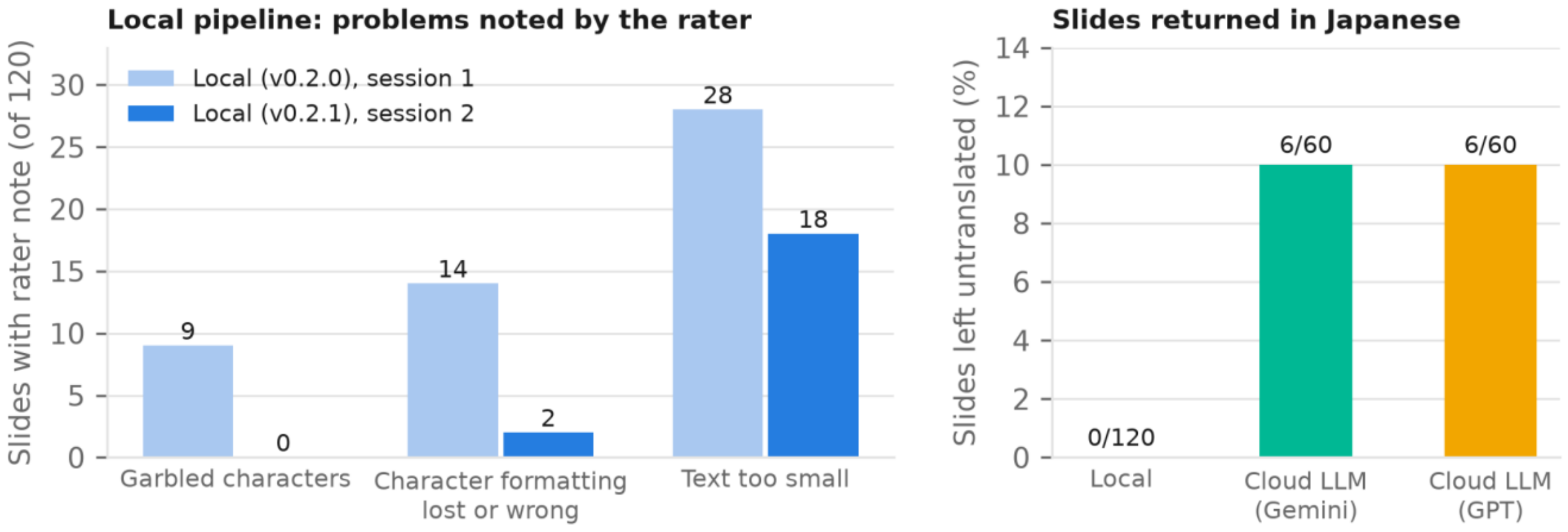

**Fig. 7.** Problems not captured by the layout error rate. Left: slides on which the rater noted a problem with the local pipeline's output, for Local (v0.2.0) and Local (v0.2.1). Right: sampled slides returned entirely untranslated by the local and two cloud LLM implementations.

# Discussion

## Principal findings

The on-premises pipeline produced an English draft in an average of 27 minutes per deck (Table 7). All three versions assessed for text quality received high mean adequacy and fluency scores, although the two adequacy raters showed low agreement (Table 6). The native English speaker edited one of 40 local segments, compared with seven for DeepL and ten for Human. Local matched the glossary terms most often. It was the only method given the glossary, which drew on existing human translations.

Layout preservation was the main challenge. In within-session comparisons, the updated local pipeline had a lower LER than DeepL and a higher LER than both Human and GPT (Table 4). The earlier local version also had a higher LER than Gemini in session 1, although the confidence interval included zero when the three contributing decks were resampled. The gap between Local and the cloud models was largest on P3 (Fig. 5), suggesting that the size of the difference may depend on the lecture material.

## Comparison with previous work

Chen et al. [8] found that machine translation performance for critical care educational texts varied across tools and target languages. Our findings complement their evaluation by addressing Japanese-to-English translation of editable medical lecture slides, where terminology, formatting, layout and translation completeness matter alongside text quality. The on-premises pipeline also provides an alternative for institutions that need to retain teaching material locally.

The high LER observed with DeepL and the lower rates obtained with multistage LLM-based slide rewriting are consistent with the findings of Kajita et al. [14]. Our re-implementation extended their approach to medical lectures using two cloud LLMs. Both implementations yielded low mean LERs on the three sampled decks (Table 3).

Each cloud LLM implementation returned 6 of 60 slides entirely untranslated (Table 7). The shared failures on slides with large internal markup suggest a practical limitation of direct slide rewriting. Although excluding untranslated slides did not change the direction of the LER comparisons, an untranslated slide can receive an LER of zero. Translation completeness should therefore be assessed alongside layout quality.

Previous studies have demonstrated the feasibility of locally deployed LLMs for clinical text processing [17, 18]. Our results extend this line of research to the preparation of medical teaching materials. The differences between Local and DeepL reflect both the translated text and the layout processing applied to it; their respective contributions could be examined in future work.

## Implications for medical schools

The local pipeline generated an English draft in an average of 27 minutes per deck, whereas one staff member estimated that conventional manual translation and revision required 5.5 hours per deck (Table 7). The automated processing time included translation and layout repair but excluded subsequent human review. Although the native English speaker made few edits to the sampled local translations, the time required to verify medical accuracy, identify omissions and correct layout problems was not measured. In practice, the pipeline could support a workflow in which administrative staff and lecturers focus on reviewing and refining automatically generated drafts. The extent to which this would reduce overall staff workload remains to be established.

Course-specific glossaries offer a practical means of maintaining consistent terminology across teaching materials. Only Local received the glossary, whose English terms were derived from existing human translations of decks P1–P4 (Table 6). Its higher glossary-term F1 score should therefore be interpreted as greater adherence to the supplied terminology. Because each glossary entry specifies a preferred English form, acceptable alternative translations may be counted as mismatches, even in decks that contributed to glossary construction. This limits the use of glossary adherence as an indicator of terminological accuracy. Once established, a course-specific glossary can be reused and updated as teaching materials are revised.

The choice of translation workflow also depends on institutional requirements for data governance and available computing resources. The GPT-based slide-rewriting method achieved a lower LER than the updated local pipeline, although both cloud LLM implementations left some slides entirely untranslated. Cloud-based rewriting also required external processing and multiple API requests per slide. The local pipeline keeps teaching materials on-premises and incurs no per-request API charges, although deployment requires suitable hardware and technical support. This approach may be particularly useful for medical schools that restrict the external transfer of teaching materials.

## Implications for evaluating translated slides

The error analysis highlights several aspects of slide quality that are not captured by LER, including font size, readability and formatting preservation. Rater A noted small text on 18 of 120 slides generated by Local (v0.2.1) and on none of the DeepL slides (Fig. 7). The local pipeline reduces font size to accommodate translated text, which may partly explain its lower LER relative to DeepL. This introduces a potential trade-off between layout preservation and readability, although readability was not directly assessed.

The comparison between the two local pipeline versions further illustrates the limitations of LER. Among the 27 slides assessed in the same session, mean LER changed little between v0.2.0 and v0.2.1 (12.4% vs. 11.5%). In a separate file-level assessment, however, the number of segments with fully preserved inline formatting increased from 0/124 to 122/124, and the updated pipeline eliminated the identified platform-specific font references.

For Local (v0.2.0), the automated layout checker detected only 46% of the element-level errors identified by the human rater. Taken together, these findings support combining human layout assessment with separate evaluations of font size, readability, inline formatting preservation and font compatibility.

## Limitations

This study included only six lecture decks on radiology and medical artificial intelligence from a single institution, which may limit the generalisability of the findings to other institutions and medical disciplines. Layout comparisons differed in slide coverage and assessment session, and a study author conducted the full layout assessment. For Local (v0.2.1), the within-session comparisons with DeepL and Human included only 28 and 19 matched slides, respectively (Table 4). The two additional blinded raters obtained the same ranking of methods as Rater A on the 36-slide subset assessed in session 1, and raw agreement between Rater A’s repeated element-level judgements across sessions was 94.9%. P values were not adjusted for multiple comparisons.

Text-quality assessments were restricted to the Local, DeepL and Human groups. Adequacy ratings showed a ceiling effect and low agreement between raters. A single native speaker of American English rated fluency and performed the post-editing. Repeated exposure to the same source segments may have influenced editing behaviour and timing. No equivalence or non-inferiority margin was specified. Only Local received the glossary, and four of the five evaluated decks contributed to its construction; independent terminology performance on P6 was not separately estimated. Text assessments used Local (v0.2.0), which produced identical translations to Local (v0.2.1).

Readability and partial translation omissions were not systematically measured. Cloud LLM evaluation covered three decks and used models different from those in the original study; cost estimates reflect prices at the time of evaluation. Conventional working times were approximate estimates from one staff member, whereas local times were obtained from system logs and excluded subsequent human review. Total staff workload under the local pipeline was therefore not measured. Student comprehension and learning outcomes were not assessed. Only publicly available materials were evaluated, so performance on restricted content and compliance with institutional data-governance requirements remain to be examined.

# Conclusions

The on-premises pipeline produced editable English drafts of Japanese medical lecture slides without external data transfer, averaging 27 minutes per deck. The sampled translations received high adequacy and fluency ratings and showed strong adherence to the supplied course-specific glossary. In within-session comparisons, layout error rates were lower than those of DeepL but higher than those of human translation and cloud-based LLM slide rewriting. Both cloud LLMs left some slides entirely untranslated, whereas none of the locally processed slides remained entirely untranslated. For medical schools seeking to retain institutional control over teaching materials, local translation followed by human review of medical accuracy, completeness, layout and readability may offer a practical workflow. Its impact on staff workload remains to be established.

## List of abbreviations

AI: artificial intelligence; CI: confidence interval; CLAP: Clinical AI Human Resources Development Program; CT: computed tomography; LER: layout error rate; LLM: large language model; MRI: magnetic resonance imaging; PET: positron emission tomography.

## Declarations

**Ethics approval and consent to participate:** Ethics review was not required for this study, which evaluated publicly available teaching materials and translation outputs rather than involving students or patients as study participants.

**Consent for publication:** The six lecture decks used in the study were publicly available online versions from which non-public material had already been removed. No individual participant information is reported.

**Availability of data and materials:** The implementation is maintained at https://github.com/tukikouyou/translate_prism. The study materials and supporting data will be made available subject to applicable rights and author agreement.

**Competing interests:** The authors declare that they have no competing interests.

**Funding:** This research was supported by the Japan Agency for Medical Research and Development (AMED) under Grant Number JP266f0137006.

**Authors' contributions:** Conceptualization, methodology, software, experiments and formal analysis—Feng Han; evaluation—Feng Han, Emir Turkes, Natsuki Sato, Hiroki Endo and Atsushi Yoshida; original drafting—Feng Han; review and editing—Feng Han, Emir Turkes, Natsuki Sato, Hiroki Endo, Atsushi Yoshida and Kohsuke Kudo; supervision—Kohsuke Kudo.

**Acknowledgements:** The authors thank the evaluators for their assessments of slide layout and translation quality and the staff involved in preparing the English teaching materials.